\documentclass[two-side,11pt]{article}
\usepackage{graphicx}
\usepackage{amsmath}
\usepackage{amssymb}
\usepackage{authblk}
\usepackage{adjustbox}

\newtheorem{definition}{Definition}

\title{Intrinsic Dimension of text embeddings as a criterion for LLM model benchmarking}

\author[1]{Alexandre Caro (acaro@uth.gr)}
\author[1]{Spiros Georgakopoulos}
\author[2]{Sotiris Tasoulis}
\author[2]{Vassilis Plagianakos}
\affil[1]{Department of Mathematics, University of Thessaly}
\affil[1]{Department of Computer Science and Biomedical Informatics, University of Thessaly}
\date{December 29, 2026}

\begin{document}

\maketitle

\begin{abstract}
    The purpose of our work consists in providing a reliable new topological criterion for benchmarking LLMs' text embedding information content. We benchmark LLM text output by computing the Intrinsic Dimension (ID) of text embeddings and establish that there exists an order relation in the complexity of the output of LLMs, where we show that LLMs generating text with higher text embeddings' ID produce text that has a higher information content, the two information metrics being used are log-perplexity of a Qwen2.5-0.5B evaluator model and compression ratio of the given LLM's generated text. We show a linear relationship between the value of an LLM's text embedding PHD and the information metrics, showing that a text with higher ID contains more information. We use two ID estimation methods on text embeddings: Persistent Homology Dimension (PHD) and Maximum Likelihood Estimation (MLE) techniques. We show that PHD increases over model publication time, from 2023 to 2026, and that within the same family of models, an increasing model parameter count is associated with increasing PHD and MLE values. A reversal process of the findings of \cite{tulchinskii2023id_robust} is demonstrated: while past models have lower ID than humans, recent models have significantly higher ID. We show that the order relation between different models' ID is invariant to embedding encoder by computing ID values on three different encoders, RoBERTa-base being the main one. Lastly, we show that ID-based orderings of models generally align with the ordering established by classical SOTA benchmarks.
\end{abstract}


\section{Introduction}

In most cases, the benchmarking of neural network models is a task that depends upon a reference dataset of questions and answers like MMLU \cite{mmlu}, GPQA \cite{gpqa}, depending on a predefined set of correct answers to different prompts. An important open problem is that there is no technique that permits to objectively compare the geometric properties of text data and benchmark the text generated by LLMs with metrics that are task-agnostic and that does not need a set of reference answers to function properly. Here we propose a new method to benchmark generated text that can be automatized and that uses the estimation of the Intrinsic Dimension of generated text data by a given set of LLMs. Using the Persistent Homology Dimension (PHD) estimation technique on text, we can topologically distinguish the outputs of different LLMs. The core hypothesis is that a model having a richer text output is going to generate text that has intrinsically more information than a model that is less capable, and we show that the amount of information contained in a given text can be modeled by its intrinsic dimension. Indeed, the manifold hypothesis \cite{brown2023verifyingunionmanifoldshypothesis} states that embedding data lies on a high-dimensional manifold, and a higher intrinsic dimension for the same embedding dimension across models implies that the text data for a given model lies on a higher dimensional space than for another model, which entails higher information content, because the minimal amount of describing variables is higher. We provide empirical evidence of this by showing a linear relationship between PHD and two independent measures of text information: log-perplexity with Qwen 2.5-0.5B \cite{qwen25} as evaluator and the compression ratio. A linear regression is established that shows that an increase in text information content in terms of perplexity and compression ratio entails an increase in PHD of such text. It is intuitive because the intrinsic dimension is defined by the minimum amount of dimensions (or variables) necessary to describe a given piece of data. Higher ID implies more variables necessary to describe text and then entails a richer text output, for the same prompt and the same maximum number of tokens allowed. This process of ID increase through models is shown to be invariant to the considered encoder, with comparable relative differences between model ID for the different encoders. A second ID estimation technique, the Maximum Likelihood Estimator (MLE) from \cite{Levina2004MaximumLE} is used following \cite{tulchinskii2023id_robust}. MLE permits to confirm the trends observed with the PHD method. The same trend of growth through model publication time appears for the MLE ID estimation technique. The article of \cite{vladislav25ID_texts} shows that texts with higher ID have higher creativity and greater lexical diversity than texts with lower ID.

In our case, the ID of text is computed from the Roberta \cite{liu2019robertarobustlyoptimizedbert} embeddings of the text, with a RoBERTa encoder, following the methodology of \cite{tulchinskii2023id_robust}. We see that a reversal progressively happens for the evolution of the ID of embeddings of different families of generated texts: first, as stated by \cite{tulchinskii2023id_robust}, ID of embeddings have statistically lower ID than human-written ones. Then, with the GPT-4o class of models in 2024, the ID becomes equal to the one of humans, and then progressively, through closed-source and open-source models that appear in 2025 and 2026, the reversal appears in the sense that now, a growing gap appears in the difference of ID between humans and LLMs, in the sense that the ID of LLM's texts increase. We show a correlation between the increasing information content and text embeddings ID. Our paper is based upon this reversal process and shows that the gap between human and AI text is growing over time. We control for
differences in prompts, text length, and encoder by having the same general setup as \cite{tulchinskii2023id_robust}, enriched by two more recent encoders called DeBERTaV3-Large \cite{he2023debertav3improvingdebertausing} with optimal GLUE score on benchmarks, and ModerBERT \cite{modernbert_warner-etal-2025-smarter} that will permit us to strengthen our findings and make a robustness check. RoBERTa-base is our reference encoder as it was the one used in \cite{tulchinskii2023id_robust}.

The same process of consistent increase of generated texts ID is observed over time for every family of models, open-source and closed-source, and for the different companies, like ChatGPT, Claude for closed-source models, and Llama, Gemma and Qwen for open-source ones. For the different families of models we compute the geometric averages of the different SOTA benchmarks to compare our new geometric criterion to an external validation target. 

We provide a set of 2970 possible prompts where the LLM's responses will be evaluated according to the protocol of \cite{tulchinskii2023id_robust}. It is a combination of 110 topics and 27 aspects of description, that create a combination of 2970 possible prompts to evaluate the ID of text embeddings in the LLM response so that we have an accurate estimation of PHD and MLE. We have open-ended generated settings and mainly judge a model's creativity and diversity of text output.

In this study we will answer the question: Can the ID of embeddings of generated text data serve as criterion to benchmark different LLMs? Our roadmap consists in showing an empirically-based consistent increase through time of the ID of generated texts of LLMs, that indicates a reversal process of the findings of \cite{tulchinskii2023id_robust} where we show that the increase of the ID indicates an increase in the amount of information contained inside the text of an LLM. The main contributions of this study are summarized as follows:

\begin{itemize}
    \item We show the linear relationship between the increase of the ID of generated texts and the increase of the information content inside these texts with two criteria, log-perplexity of a Qwen 2.5-0.5B \cite{qwen25} evaluator model and compression ratio of the text information;
    \item A new geometrical criterion for benchmarking text generated by LLMs is proposed that complements model evaluation based on a reference questionnaire and that relies upon evaluating intrinsic geometric complexity of generated text data through PHD Intrinsic Dimension;
    \item It is shown that the ID of generated texts consistently increases through publication time for closed and open-source models;
    \item The number of parameters in the model is shown to be one of the most important parameters that influence the ID of generated text;
    \item A simple benchmarking text dataset is proposed that serves as a basis for comparison of generated text across different models.
    \item A reversal process of the results of Tulchinskii \cite{tulchinskii2023id_robust} is observed where the ID of AI generated texts progressively increases and surpasses the one of human written text
    \item A robustness check of the RoBERTa-base encoder is done by adding two more recent SOTA encoders, namely DeBERTaV3-Large \cite{he2023debertav3improvingdebertausing} that has the maximal GLUE score on benchmarks, and ModerBERT \cite{modernbert_warner-etal-2025-smarter}, that confirm the trends observed by RoBERTa-Base in terms of intrinsic dimension.
    \item We summarize the classical benchmarks with the arithmetic averages and geometric averages of the different benchmark accuracies so that the SOTA benchmarks can be summed up in one number for better overall comparability.
    
\end{itemize}

\section{Related Work}
\label{Related Works}
Current techniques for LLM benchmarking are diverse, with reasoning benchmarks such as ARC \cite{chollet2019arc}, common sense inference benchmarks like HellaSwag \cite{zellers2019hellaswag} or CommonSenseQA \cite{talmor2019commonsenseqa}, coding benchmarks like HumanEval \cite{humaneval}, MCQ benchmarks such as MMLU \cite{mmlu}, OpenBookQA \cite{mihaylov2018openbookqa}, and PIQA \cite{bisk2019piqa}. These benchmarking techniques rely heavily on evaluating the correctness of LLM response, therefore its knowledge, comparing its answer to a reference answer, and not really the amount of information present in a certain response to a prompt or the ID of a model's answer. Other SOTA benchmarking methods like diversity metrics (SELF-BLEU \cite{zhu2018texygenbenchmarkingplatformtext}, distinct\_n \cite{li2016diversitypromotingobjectivefunctionneural}) permit to compare models as well, but they lack the integrative information that the ID gives, where it can be seen that the ID measures the geometric complexity of the full token embedding manifold, while classical metrics give pairwise similarity metrics between two different texts. Self-BLEU and distinct\_n still rely on a reference set of outputs, whereas the PHD criterion does not and is therefore task-agnostic.

Shannon \cite{shannon} showed using English language prediction experiments that a more varied and richer language yields higher entropy, more information and more bits per word. \cite{bentz2016wordentropynaturallanguages} shows that languages that are structurally richer (containing more cases, inflexions, complex word forms) carry more entropy per word. The work of \cite{tulchinskii2023id_robust} demonstrates that human languages do not have the same ID and that the ID of text embeddings differs between languages. A parallel can be established from these references between the ID of language and the information content of the text, even if they are studied separately in the literature. Higher information density in text embeddings makes them lie on a manifold with higher intrinsic dimension, as we show later. An information-theoretic analysis of language was also conducted by \cite{futrell2022information} that tells that human languages have evolved to transfer a maximum of information over a minimal amount of signal. Natural language is therefore dense by design, and this would explain why more capable models would produce text with more information density that relies on an embedding space with higher ID.
 
Several works have established that text data respect the manifold hypothesis, and that sequences of text lie on low-dimensional manifolds relatively to the dimensionality of the embedding space. For example, \cite{Cai2021IsotropyIT} indicate that there are clusters in the embedding space regarding the different concepts of text data, and that their embedding spaces lie on a low-dimensional manifold. The work of \cite{valeriani2023geometryhiddenrepresentationslarge} indicates that through the layers of transformers the feature manifolds have varying intrinsic dimensions, with an intrinsic dimension increasing in the first layers and contracting from the middle layers, which is a comparable process found by \cite{ansuini2019intrinsicdimensiondatarepresentations} in Convolutional Neural Networks. 

Other works show that the text data manifold is not necessarily smooth: \cite{robinson2025tokenembeddingsviolatemanifold} show that the different tokens and their neighborhoods have singularities and their dimensionalities are non-constant, whereas the work of \cite{jakubowski2020topologywordembeddingssingularities} proposes that text data lies on a pinched manifold or quotient manifold that can be estimated by the study of persistent homology.

Therefore, the middle ground between the smooth perception of text embedding space and a non-smooth one is a local, stratified space, that looks more like a fractal, and where the PH-dimension \cite{schweinhart2020fractaldimensionpersistenthomology} is defined because it satisfies a regularity of type Ahlfors on the measure. The use of particular Intrinsic Dimension estimation techniques such as Persistent Homology Dimension (PHD) or MLE is based upon the fact that the text data manifold is consequently not exactly smooth, but more local or stratified, like a fractal \cite{gromov2023languagedimensionsintrinsicdimensions,alabdulmohsin2024fractalpatternsilluminatesuccess}. The work of \cite{tulchinskii2023id_robust} justifies the use of PHD and MLE as ID estimation methods in text embeddings because they are more robust to the high variance of ID present in text data when randomly sampling different subtexts in a given text point cloud. Other ID estimation techniques like TwoNN \cite{Facco2017} or MADA \cite{MADA} were not used because \cite{tulchinskii2023id_robust} showed that they were not robust enough to the high variance of ID in text point clouds previously described.

\section{Background}

This work uses the concept of Persistent Homology and the deriving variable implied by it, the Persistent Homology Dimension (PHD) estimate of the Intrinsic dimension. It also uses concepts regarding manifolds and fractals. We define manifolds because the use of the MLE ID estimation technique is justified by the manifold hypothesis and the local approximation.

\subsection{Manifolds and fractals}

The definition of a manifold is important in this study, because the manifold hypothesis is the main background hypothesis and model for data distribution in Machine Learning, and text data locally lie on manifolds for part of the literature.

A manifold $\mathcal{M}$ is a topological space in $\mathbb{R}^n$ that is both Hausdorff and second countable. The Hausdorff property ensures that any two distinct points of $\mathcal{M}$ possess disjoint neighborhoods. Second countability implies the existence of a countable basis of open sets such that every open subset of $\mathcal{M}$ can be expressed as their union \cite{Lee2002IntroductionTS}. Locally, a manifold is homeomorphic to Euclidean space, meaning that for every open set $U \subseteq \mathcal{M}$, a continuous and bijective mapping $\phi$ exists to an open set $V \subseteq \mathbb{R}^n$.

A manifold is reconstructed through an atlas of charts, represented by an indexed set $(U_{i}, \phi_{i})_{i\in I}$, where $\phi_i$ are homeomorphisms mapping open subsets of $\mathcal{M}$ to open subsets of $\mathbb{R}^n$. A smooth manifold is defined as an $n$-manifold where, for every pair of charts, the transition map is a diffeomorphism. A Riemannian manifold $(\mathcal{M}, g)$ is further characterized by a smooth, positive-definite inner product $g_p$ at each point $p \in \mathcal{M}$, which is known as the Riemannian metric.

Fractals have been discovered by the mathematician Benoit Mandelbrot \cite{Mandelbrot1982}. They are sets $F$ where the Hausdorff dimension is strictly superior to the topological dimension according to \cite{Mandelbrot1982}, i.e. $\dim_HF>\dim_TF$. They cannot be assimilated to a manifold because they are spaces that cannot be considered as locally homeomorphic to Euclidean space. Fractals are different non-smooth spaces that have a property of self-similarity, that are defined iteratively and that have a fractal dimension, according to the less restrictive and more recent definition of \cite{FalconerFractal}. There are two main kinds of fractals: self-similar fractals like the Sierpinski triangle, and strange attractors, such as the Ikeda attractor \cite{Jaquette2020}.

\subsection{Intrinsic Dimension}

The notion of Intrinsic dimension refers to the minimal amount of variables that can be used to describe a given dataset without losing too much information. It is a central concept in the AI world because neural networks function by interpreting and topologically analyzing the data manifolds present in the ambient Euclidean space data, and transform this ambient Euclidean manifold into topologically more simple feature manifolds whose intrinsic dimension evolve during neural network training \cite{alex2026} and through the layers \cite{ansuini2019intrinsicdimensiondatarepresentations}. These feature manifolds each have an intrinsic dimension that indicates that data intrinsically lies on lower-dimensional, fractal-shaped spaces. We motivate the use of the PHD ID estimation technique by the fact that the intrinsic space is a fractal.

\subsection{Persistent Homology}

The notion of Persistent Homology is central in our work because the estimation of the ID is done through the Persistent Homology Dimension (PHD) intrinsic dimension estimation technique used in \cite{tulchinskii2023id_robust} and defined in \cite{Adams_2020, schweinhart2020fractaldimensionpersistenthomology}. The manner in which Persistent Homology is evaluated is by computing Vietoris-Rips complexes on a point cloud and estimating how the homology groups change with the increasing $\epsilon$-radius of the balls that the Vietoris-Rips complex is built with. The growing $\epsilon$ establishes a resultant filtration on the set of complexes that allow us to establish the persistence of certain features through $\epsilon$, as well as their beginning and end.

Let $X_n=(x_1, \dots, x_n)$ be a point cloud in an embedding space $\mathbb{R}^D$ of embedding dimension $D$. The work of \cite{birdal2021intrinsicdimensionpersistenthomology} is foundational for computing the Persistent Homology Dimension of a point cloud. For a given point cloud of increasing size $n\in\{n_1, \dots, n_J\}$, they compute the Vietoris-Rips (VR) filtration VR(X\_n) and compute the 0-persistence cycles $\gamma_i$ of this VR complex, whose features are the connected components in the simplex. Homology features of this VR complex are all born at the beginning and die at different values of $\epsilon$, the radius of balls constructing the VR-complex. From the persistence cycles they compute their lifetime equal to $|I(\gamma)|=death(\gamma)-birth(\gamma)$. The death times of these connected components are equal to the lengths of the edges of the Minimal Spanning Tree (MST) of $X_n$, and they \cite{birdal2021intrinsicdimensionpersistenthomology,tulchinskii2023id_robust} compute 

\begin{equation}
    E_{\alpha}^0(X_n)=\sum_{\gamma\in PH_0(VR(X_n))} |I(\gamma)|^{\alpha} = \sum_{e\in MST(X_n)} |e|^{\alpha}
\end{equation}

From that, they compute the Persistent Homology Dimension using this definition:

\begin{definition}[Persistent Homology Dimension]
    The Persistent Homology Dimension of a point cloud $X_n$ is defined as follows:
    $$PHD_0(X_n) = inf \{\alpha:  \ \exists C > 0 \ s.t. \ E_{\alpha}^0(x) < C \ \forall x \subset X_n\}$$

    Namely, it is the minimum of the $\alpha$ such that the quantity $E_{\alpha}(x)=\sum_{\gamma\in PH_0(VR(x))} |I(\gamma)|^{\alpha}$ is finite for a given $C\in\mathbb{R}^+$ for all possible subsets $x$ included in $X_n$.
\end{definition}

Since we have $E_{\alpha}^0\approx n^{\frac{d-\alpha}{d}}$ \cite{birdal2021intrinsicdimensionpersistenthomology}, then a closed-form least squares is fitted on a line that has the slope $\kappa=1 - \frac{\alpha}{d}$ because $\log E_0^{\alpha}(X_n)=(1-\frac{\alpha}{d})\log(n)+const$. The linear regression then permits to obtain the value of the slope and $d=\frac{\alpha}{1-\kappa}$.

The work of \cite{Jaquette2020} shows that the PHD ID estimation technique is a good proxy to estimate the fractal dimension of a set and can replace the classical box-counting dimension that calculates the fractal dimension of a set $\lim_{\epsilon\rightarrow0} \frac{\log N_{\epsilon}(X)}{\log 1/\epsilon}$.

\section{Methodology}

The linear representation hypothesis \cite{park2024linearrepresentationhypothesisgeometry, bricken2023monosemanticity,  kuznetsov2024robustaigeneratedtextdetection} states that most concepts in text data are spanned by a one-dimensional space, while a minority of concepts remain multidimensional. It implies that a higher intrinsic dimension in the average prompt response from an LLM, under the linear representation hypothesis, suggests an increase in the average number of concepts present in a passage of a certain token size produced by an LLM on average. Thus our benchmark proposes Intrinsic Dimension as a criterion for evaluating the creativity of a model's response and the diversity of concepts present in a certain point cloud of tokens.

In the context of evaluation of intrinsic dimension of text data, \cite{tulchinskii2023id_robust} show that with another method called MLE \cite{Levina2004MaximumLE}, PHD (Persistent Homology Dimension) is the most robust ID estimation technique for text embeddings. This PHD method, with the MLE one, are therefore going to be our references when comparing intrinsic dimensions of generated texts between different AI models. An important observation in our experiments is that the order relation between the intrinsic dimensions of generated texts between the two techniques remain generally the same, that is, if the PHD estimate of the ID for model A is lower than for model B, the MLE method has most of the time the same order, confirming the robustness of the order relation between two models. The same relation is kept when we add two other more recent encoders called DeBERTaV3-Large \cite{he2023debertav3improvingdebertausing} and ModernBERT \cite{modernbert_warner-etal-2025-smarter} where the same difference between the PHD and MLE values are reported for the embeddings of the different models that are evaluated.

We compare in Section \ref{Comparison ID} the increase of the classical benchmarking scores available publicly for the given open-source models (MMLU Pro \cite{wang2024mmluprorobustchallengingmultitask}, GPQA Diamond \cite{rein2023gpqagraduatelevelgoogleproofqa}, HLE \cite{hle2026}, and other available classical criteria described before in Section \ref{Related Works}) with the new proposed criterion and see a correspondence in the increase between the different classical criteria and the overall increase of the ID of embeddings of generated texts as we show on tables \ref{tab:Benchmark GLM-Qwen-GPT},  \ref{tab:Benchmark Qwen-Muse} and \ref{tab:Benchmark_Gemma3_4}, where it seen that higher Geometric Average of classical SOTA benchmarks is in general accompanied by higher PHD value for a given model.

\subsection{Persistent Homology on text point clouds and information computation}

We first generate a set of $N$ answers by prompting the model with $N$ different prompts. It will enable us to evaluate diverse answers of a given model on different subjects.

We then clean the text by removing the linebreaks and double spaces as they interfere with the tokenizer. Then we embed the point cloud that contains a number of tokens equal to $T_{max}$, which will be in practice equal to the maximal size in tokens of the LLM's generated answer to a given prompt, with a maximal cap equal to 512. Then we tokenize the point cloud using either RoBERTa \cite{liu2019robertarobustlyoptimizedbert}, DeBERTaV3-Large \cite{he2023debertav3improvingdebertausing} or ModernBERT \cite{modernbert_warner-etal-2025-smarter} encoders. From the embedded point cloud that has $T_{max}$ tokens we then compute the PHD and MLE ID estimation techniques directly.

Using the methodology from \cite{birdal2021intrinsicdimensionpersistenthomology} on the full point cloud would yield a variance that is too high. Therefore we have to sample the text point cloud in a specific way and that is done according to the work of \cite{tulchinskii2023id_robust}. Referring to Section 3.3, to compute the PHD ID estimation technique we need to sample point clouds that are of increasing size so that we can find the slope $\kappa$ of the $\log E_{\alpha}^0$ expression and from that we will have the intrinsic dimension $d=\frac{\alpha}{1-\kappa}$. We fix $\alpha=1$ in all experiments. Then, from the text point cloud containing $T_{max}$ points, we will resample it several times, with an increasing size of subsamples of tokens, so that we can compute this slope for a varying amount of $I=\{n_1,\dots,n_J\}$ sample lengths, with $n_1$ the minimal size being equal to 50, fixed in our experiments, and $n_J$ the maximal size being equal to $T_{max}$ points. The difference of size between two consecutive $n_i$ and $n_{i+1}$ sample sizes is fixed to a value of $\Delta n$ equal to 40, so that we have a set of randomly sampled point clouds that go from 50 to $T_{max}$ tokens of size and which size differ by 40 between two consecutive samples. To further stabilize the variance, we do, for every point size, a number of reruns of the calculation equal to $n_{min}$ that will be equal to 3. For each rerun, we compute the MST of the point cloud of size $n_i$, and compute its total length, as an estimate of $E_{\alpha}^0$ as said in Section 3.3. When all the reruns are done, we then take the median of the 3 computed lengths, and this is the length of the MST that will correspond to this sample size. We then compute the slope $\kappa$ with a linear list squares. We repeat this procedure for every sample size for a $n_{reruns}$ number of reruns and then take the mean of the estimated slopes $\kappa$ to increase the statistical robustness of the estimation and decrease the variance. Then with the estimated $\kappa$ we compute $PHD=\frac{1}{1-\kappa}$.

For computing the Maximum Likelihood Estimation (MLE) ID estimation techniques we use the scikit-dimensions library \cite{skdim} and compute it directly on the point cloud of maximal size $n_J$ equal to $T_{max}$.

To calculate the information metrics, we compute the log-perplexity \cite{Jelinek1977PerplexityaMO}, compression ratio \cite{delétang2024languagemodelingcompression} and distinct\_2 metric \cite{li2016diversitypromotingobjectivefunctionneural} on a subset of the generations and models. The text is first preprocessed by eliminating the line breaks and double spaces. Then The log-perplexity \cite{Jelinek1977PerplexityaMO} is evaluated by computing the negative log-likelihood of the generated text with a Qwen2.5-0.5B \cite{qwen25} evaluator model. The compression ratio \cite{delétang2024languagemodelingcompression} is computed per preprocessed text using the ratio compressed size/raw size, the compression algorithm being used is the LZMA 2 algorithm. The preprocessed text is first encoded using utf-8 algorithm and then compressed using LZMA 2 algorithm with a preset of 9, and then we calculate the ratio compressed size/raw size. The use of Qwen2.5-0.5B is justified for the perplexity because a model of small size will prevent the possibility of memorization of the different tokens that it is exposed to. We do it to establish a relationship between the information content of text embeddings and their PHD ID.

\subsection{A diverse set of prompts}
\label{Prompts}

In our work we also release the set of prompts that were used to benchmark the different models' intrinsic dimension. Each model has to answer the same $N$ set of prompts, in the same order, to not have any bias in the input text data of the model. We present to the models $N$ different prompts that are the result of a certain combination of topics and aspects. We used
$N = 1000$ for each model to conduct our experiments. Each prompt has the following template form:

"Write a single-paragraph encyclopedic passage of about $\{n_{words}\}$ words about \{topic\}. \{aspect\} Write in fluent, factual prose suitable for a reference work. Do not use bullet points, headings, or lists; write continuous prose on this one topic only."

From this prompt we limit the amount of words that a given model generates to answer to a given sentence with the variable $n_{words}=220$, so that there is no bias in that aspect, because it constrains the way the LLM can express itself, how many words it can use, which is important for ID estimation of a given answer. This variable is the same for every model in the benchmark.

The main variables that change are {topic} and {aspect}, and it changes the way the LLM will express itself by changing the topic of the prompt and the way the model will answer it, to generate a maximum amount of output diversity. The different combinations of the 110 topics and the 27 aspects yield a number of 2970 possible prompts for the benchmark.

After, for each generated passage, the ID of the point cloud of size $T_{max}$ is computed, and the final ID is the average of all the IDs of the answers that were generated over all the combinations of topics and aspects.

This dataset of prompts can be used as a benchmark for others to compare the ID of their models on these reference prompts.

\section{Experimental Results}

\subsection{A linear relationship between PHD and information metrics}
\label{Information metrics}
\begin{figure*}[h!]
	\centering
	\includegraphics[width=1\linewidth]{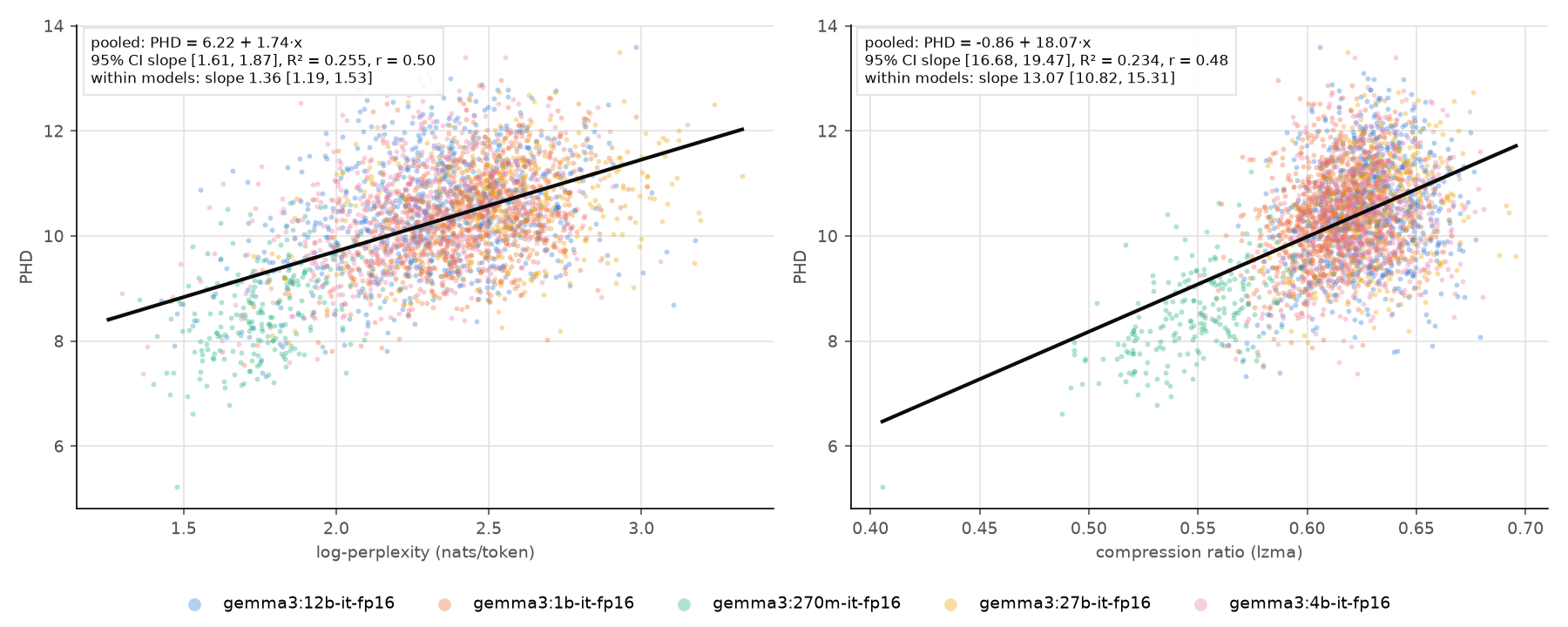}
	\caption{This experiment shows that RoBERTa-based of generated text data increases with log-perplexity and compression ratio for the Gemma 3 family of models.}
	\label{fig:linear_regressin_gemma3}
\end{figure*}

A linear regression was done to establish the nature of the relationship between different criteria of information present in text and its intrinsic dimension. Two criteria for information were evaluated: log-perplexity \cite{Jelinek1977PerplexityaMO} of the generated text with an LLM evaluation where the evaluator model is Qwen 2.5-0.5B \cite{qwen25} and the compression ratio of the text using the LZMA algorithm \cite{delétang2024languagemodelingcompression}. Our results consistently show that generated embeddings with higher PHD tend to have higher information as well, with both higher perplexity and compression ratio. Figure \ref{fig:linear_regressin_gemma3} shows that there exists a linear relationship between text ID and log-perplexity as well as between PHD and compression ratio, showing that PHD can be a criterion with which to judge text information to benchmark models to judge if their text contains more information. The encoder used here in subsection \ref{Information metrics} to compute the text embeddings is in this experiment, the reference one from \cite{tulchinskii2023id_robust}, namely RoBERTa-Base. The code and data for the experiments are available at: https://github.com/AlexandreCaro/Benchmarking-Model-ID.

\begin{figure*}[h!]
	\centering
	\includegraphics[width=1\linewidth]{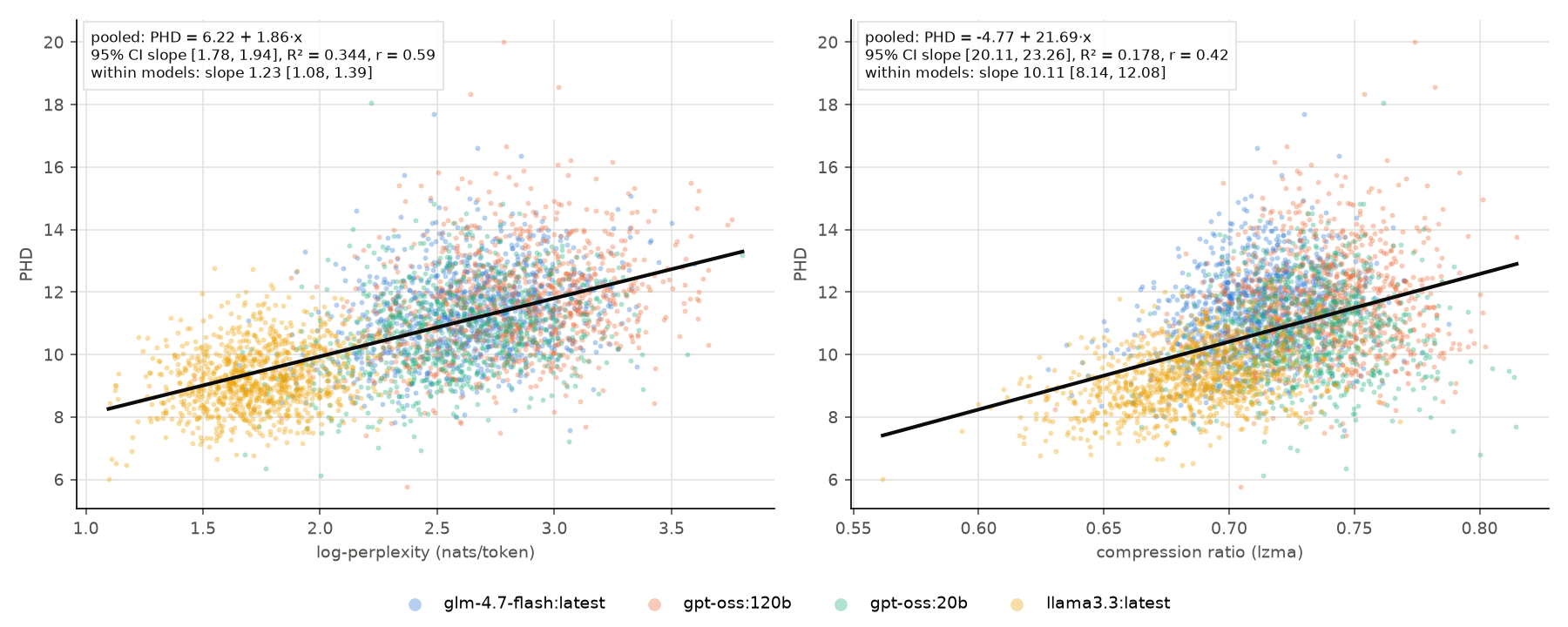}
	\caption{This experiment shows that PHD of generated text data increases with log-perplexity and compression ratio for the GLM-4.7 Flash, GPT-OSS and Llama 3.3 families of models.}
	\label{fig:linear_regression_glm_gpt}
\end{figure*}

In the two cases a moderately strong Pearson Correlation with an extremely low p-value were found for most of the coefficients of the linear regression for the two information metrics. For all models present on \ref{fig:linear_regression_glm_gpt} for example, with a number of evaluated passages of 3693, for log-perplexity, the slope is $1.86$, the Pearson Correlation is $0.59$, the p-value is $1.1\times10^{-262}$. For the compression ratio, for all models on the same figure, the slope is $21.68$, the Pearson Correlation is $0.42$, and the p-value is $3.5\times10^{-121}$. Therefore an important contribution of our work is to show that ID of generated texts and the amount of information they provide are directly correlated, showing that the ID can serve as a criterion for text information measure.

\begin{figure*}[h!]
	\centering
	\includegraphics[width=1\linewidth]{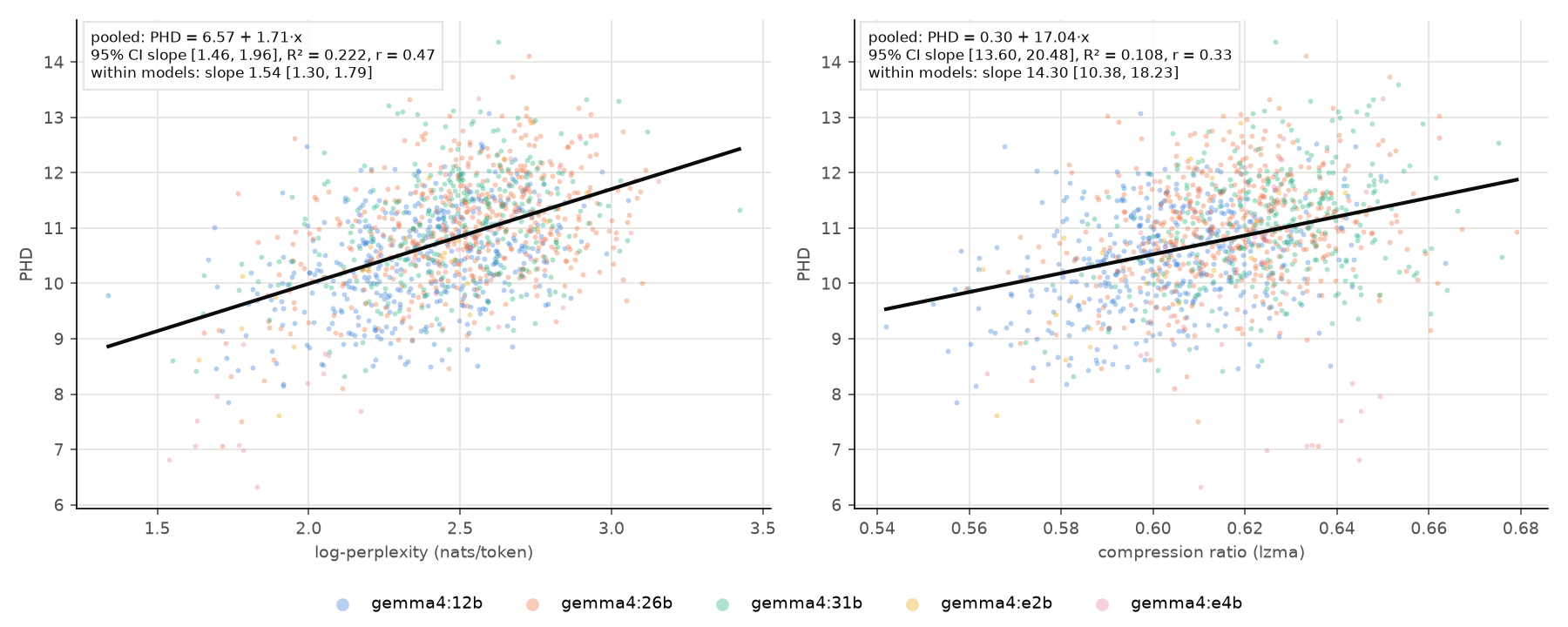}
	\caption{This experiment shows that RoBERTa-based PHD of generated text data increases with log-perplexity and compression ratio for the Gemma 4 model family.}
	\label{fig:linear_regression_gemma4}
\end{figure*}

The same trend can be seen for the Gemma 4 family of models, where an increase of log-perplexity and compression ratio can clearly be seen as well on Figure \ref{fig:linear_regression_gemma4}. 

\begin{figure*}[h!]
	\centering
	\includegraphics[width=1\linewidth]{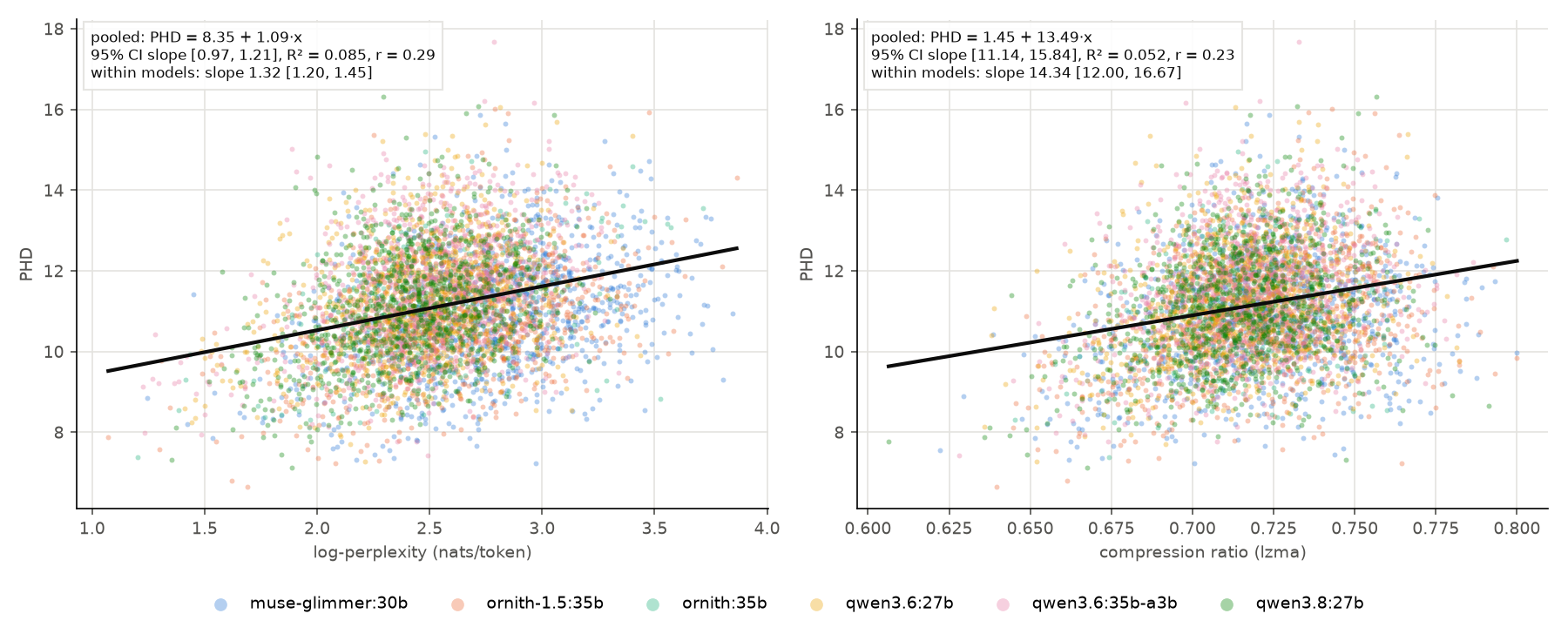}
	\caption{This experiment shows that ID of generated text data increases with two metrics of information for the Ornith, Muse-glimmer and Qwen families of models, namely the log-perplexity and compression ratio of the text.}
	\label{fig:linear_regression_ornith}
\end{figure*}

Other families of models show the same behavior of simultaneous increase between text embeddings ID and information content. For example, one can see that on Figures \ref{fig:linear_regression_ornith} and \ref{fig:linear_regression_glm_gpt}, an increase in text ID is accompanied by a linear increase in log-perplexity and compression ratio. 

\begin{figure*}[h!]
	\centering
	\includegraphics[width=1\linewidth]{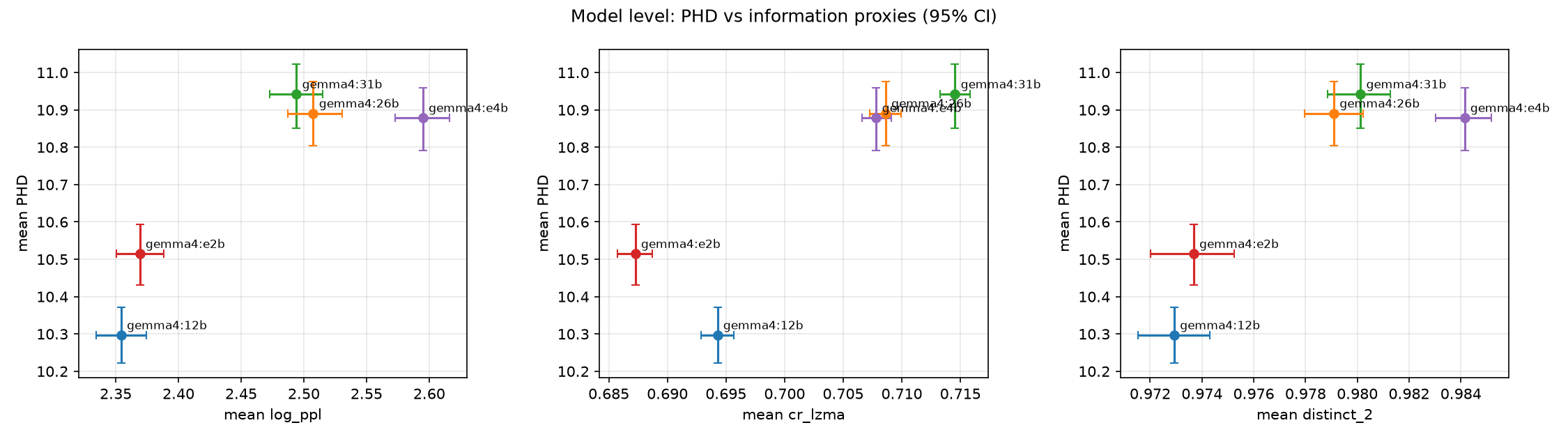}
	\caption{This experiment shows the boxplots of PHD calculated with RoBERTa and information metrics for 3 different criteria, the log-perplexity of the Qwen 2.5 0.5B as evaluator, the compression ratio of the text content, and the diversity of text with the distinct 2 variable.}
	\label{fig:phd_model_gemma4}
\end{figure*}

\begin{figure*}[h!]
	\centering
	\includegraphics[width=1\linewidth]{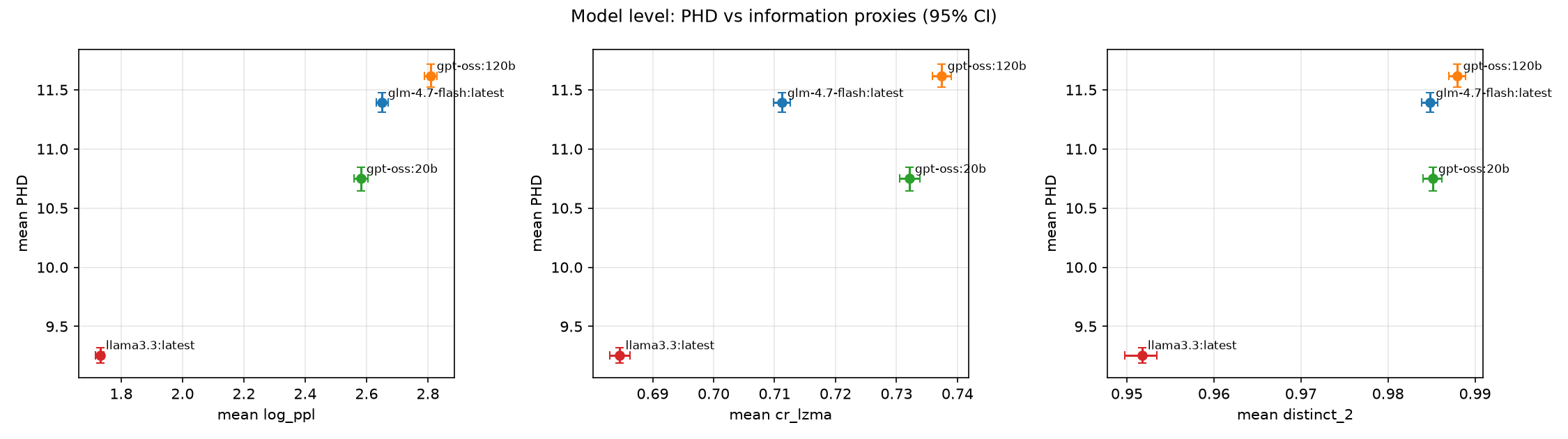}
	\caption{This experiment shows the boxplots of PHD calculated with RoBERTa and information metrics for 3 different criteria, the log-perplexity of the Qwen 2.5 0.5B as evaluator, the compression ratio of the text content, and the diversity of text with the distinct 2 variable for different model families: GLM-4.7 Flash, GPT OSS 20B and 120B and Llama 3.3. We see a clear increase in the log-perplexity, compression ratio and distinct\_2 variable across models.}
	\label{fig:perplexity_glm_oss}
\end{figure*}

Other elements show the relationship between PHD and information content of models. It can be seen on Figures \ref{fig:phd_model_gemma4} and \ref{fig:perplexity_glm_oss} that on average the models increase their information content through 3 different variables that characterize the information content inside a given text embedding: the log-perplexity of a judge LLM, here the Qwen 2.5-0.5B series, then the compression ratio of the text and then the diversity of text with distinct 2 variable that represents the share of word pairs that are unique. It is observed that models with more parameters bring a lower amount of repetitions.

Figure \ref{fig:linear_regression_ornith} shows that the same linear relationship between the increase of PHD and the increase of log-perplexity and compression ratio can be seen across a diverse set of models coming from different model families, namely the Muse-Glimmer class from Meta, the Ornith class and the Qwen class. 

\subsection{The increase of ID across model publication time}

\begin{figure*}[h!]
	\centering
	\includegraphics[width=1\linewidth]{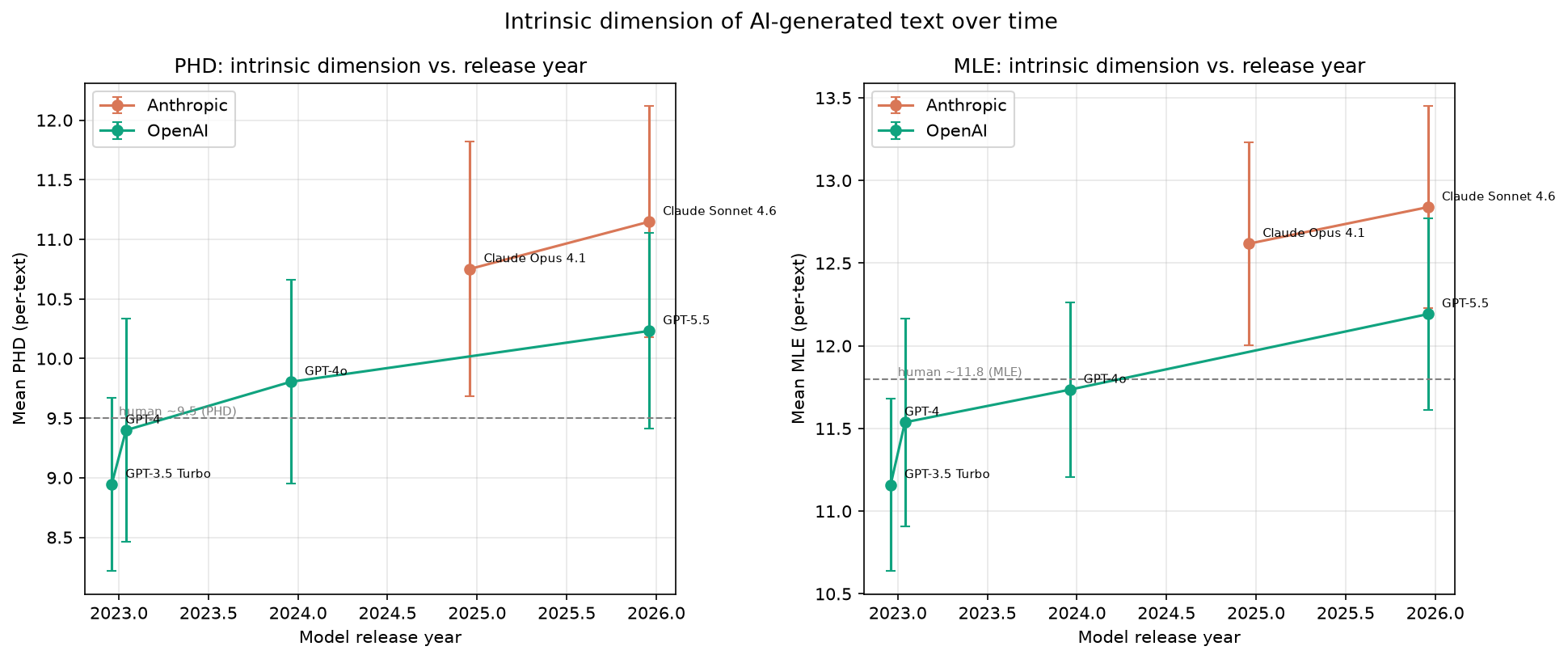}
	\caption{This experiment shows that ID evolution of generated text data increases through time, showing that text generated by different models contain information that substantially increases over model iterations.}
	\label{fig:ID_Evolution_Accross_Time}
\end{figure*}

In this study, we show that the Intrinsic Dimension of generated text data increases over time. Indeed, we pass from a text of general lower complexity generated by GPT3.5 to a text of complexity on par with humans with GPT4o to a text with richer information density than the one written by average humans with GPT5 and beyond on the OpenAI models benchmark. Whereas before, with the works of Tulchinskii \cite{tulchinskii2023id_robust}, AI models could be distinguished from humans by the fact that the text they generated had lower ID than the one of humans (8 against 9.5), now the problem is inverted, and the text generated by LLMs have higher ID than the one of humans, making the PHD ID estimation method still reliable for AI content detection. Table \ref{tab:PHD and MLE of Different AI models through time} and \ref{fig:ID_Evolution_Accross_Time} show that closed-source AI models that tend to see richer generated text content see as well in parallel an increase in the PHD ID of their generated text data. It is a process that can be seen for both OpenAI models and Anthropic models. From the results of the PHD dimension it is clear that the manifold hypothesis \cite{brown2023verifyingunionmanifoldshypothesis} is respected here for neural networks, and that the manifolds that are analyzed by the neural network are in fact of fractal dimension, yielding much richer feature representation power than simpler Euclidean manifolds. A fractal set permits to have a much denser distribution of coherent information than a euclidean one, because the shape of the fractal manifold can be arbitrarily complex \cite{Mandelbrot1982,FalconerFractal} and can be of highly dynamic and changing curvature in its surface \cite{alabdulmohsin2024fractalpatternsilluminatesuccess, gromov2023languagedimensionsintrinsicdimensions,fractalcurvature}. Fractal sets can have a great hypersurface of dimension $N$ inside of a space of dimension $N+1$ with a minimal hypervolume, the Koch snowflake and Menger Sponge being classical examples \cite{Mandelbrot1982,FalconerFractal}.

\begin{table*}[h!]
    \caption{Increase of the ID of closed-source models through time for Anthropic.}
    \label{tab:PHD and MLE of Different AI models through time}
    \centering
    \makebox[\textwidth][c]{
    \begin{tabular}{c|c|c|c}
    \hline
     $Model$ & $Year$ & $PHD$ & $MLE$\\ \hline

     Claude-Opus-4.1 & 2025 & $10.78\pm1.00$ & $12.62\pm0.62$  \\ \hline 
     Claude Opus 4.8 & 2026 & $11.09\pm1.00$ & $12.75\pm0.60$ \\ \hline 
     Claude Sonnet 4.6 & 2026 & $11.07\pm1.00$ & $12.79\pm0.59$ \\ \hline 
     Claude Fable 5 & 2026 & $11.15\pm1.46$ & $12.63\pm0.64$ \\ \hline 
     Claude Sonnet 5 & 2026 & $11.27\pm0.93$ & $12.84\pm0.57$
     \end{tabular}
     }
\end{table*}

A reversal process can be seen happening on Figure \ref{fig:ID_Evolution_Accross_Time}  concerning the ID of the text embeddings through model time publication, where first the ID of models is lower than humans as shown by \cite{tulchinskii2023id_robust}, then the ID becomes equal, and as time goes on the ID increases and becomes more and more dissimilar to humans in the opposite way, models' ID consistently beating the average value of 9.5 for the English language measured by \cite{tulchinskii2023id_robust}. Only the English language was used in the prompts and the model's answers, so our results stay at least for the English language. Future work may investigate if this reversal process stays true for other languages as well. In this subsection only RoBERTa-based embeddings are used to attest the reversal on Figure \ref{fig:ID_Evolution_Accross_Time} because \cite{tulchinskii2023id_robust} computed the ID of humans only with the RoBERTa encoder, therefore only this encoder can be used if we want to study the evolution of the text embeddings of AI models relatively to the one of humans.

Moreover, different trends in ID increase can be detected for models from different companies. Models from Anthropic generate text that have a substantially superior ID to the ones of humans and the ones of OpenAI, with the highest observed in this study, surpassing the Open-source ones. 

Another important fact that can be seen is that ID can potentially be used to identify which model generated a sufficiently long amount of text, to know what is the source of a given text, or guess at least which are the possible candidates that could have generated it. Figure \ref{fig:ID_Evolution_Accross_Time} clearly shows that the different closed-source models can be differentiated between them by the ID of their generated texts alone.

Importantly, Figure \ref{fig:ID_Evolution_Accross_Time} shows that the text generated by the different AI models contain information that rapidly increases over time. Indeed, the ID refers to the minimal amount of variables that can be used to describe a given dataset. Topologically, it means that the manifold the data lies upon has a dimensionality that increases over time, and since hyperballs of dimension $d$ have an hypervolume of dimension $O(r^d)$, it means that the richness of the representational space increases over model publication time on average through the different AI models.

Another fact can be seen on Table \ref{tab:PHD and MLE of Different AI models through time}, is that with an increasing publication time, the ID of texts generated by anthropic models increases as well, with the most recent of our study, Claude Sonnet 5, having the highest ID among all.

\subsection{The increase of ID through model parameters}

An important finding of our study rests on the fact that we observe that for a given class of Open-source models, the ID of generated text clearly increases with the number of parameters. 

\begin{table*}[h]
    \caption{Increase of the ID through model parameters.}
    \label{tab:PHD and MLE of Different AI models through their parameters}
    \centering
    \makebox[\textwidth][c]{
    \begin{tabular}{c|c|c|c|c}
    \hline
     $Model$ & $Parameters$ & $Encoder$ & $PHD$ & $MLE$ \\ \hline

     Llama 3.2 & 1B & $RoBERTa$ & $8.67\pm0.75$ & $10.89\pm0.57$ \\ \hline 
     Llama 3.2 & 3B & $RoBERTa$ & $9.00\pm0.82$ & $11.12\pm0.57$ \\ \hline 
     Llama 3.2 & 1B & $DeBERTaV3-Large$ & $10.73\pm1.15$ & $13.76\pm0.93$ \\ \hline 
     Llama 3.2 & 3B & $DeBERTaV3-Large$ & $11.09\pm1.13$ & $14.00\pm0.86$ \\ \hline 
     Llama 3.2 & 1B & $ModernBERT$ & $7.11\pm0.75$ & $11.52\pm1.09$ \\ \hline
     Llama 3.2 & 3B & $ModernBERT$ & $7.55\pm0.76$ & $12.18\pm1.01$ \\ \hline 
     \end{tabular}
     }
     
\end{table*}

Table \ref{tab:PHD and MLE of Different AI models through their parameters} shows us that the PHD or MLE ID of an AI model increases with parameter size, independant of the considered encoder. Each encoder has its intrinsic dimension value, with, in general, the PHD of ModernBERT being the lowest, followed by the PHD of RoBERTa and then the DeBERTaV3-Large having the highest value. We can clearly see that, for every encoder, $PHD\_Llama3.2\_1B<PHD\_Llama3.2\_3B$ and $MLE\_Llama3.2\_1B<MLE\_Llama3.2\_3B$ which estabishes the robustness of the method, with a result invariant through encoders, and an ID that increases with model parameter size.

The methodology used to differentiate the ID of these models consists in asking them to write a text of 220 words about a given combination of subject and method, with the same order of combination so that their output is comparable, as explained in Section \ref{Prompts}.

\begin{figure*}[h!]
	\centering
	\includegraphics[width=1\linewidth]{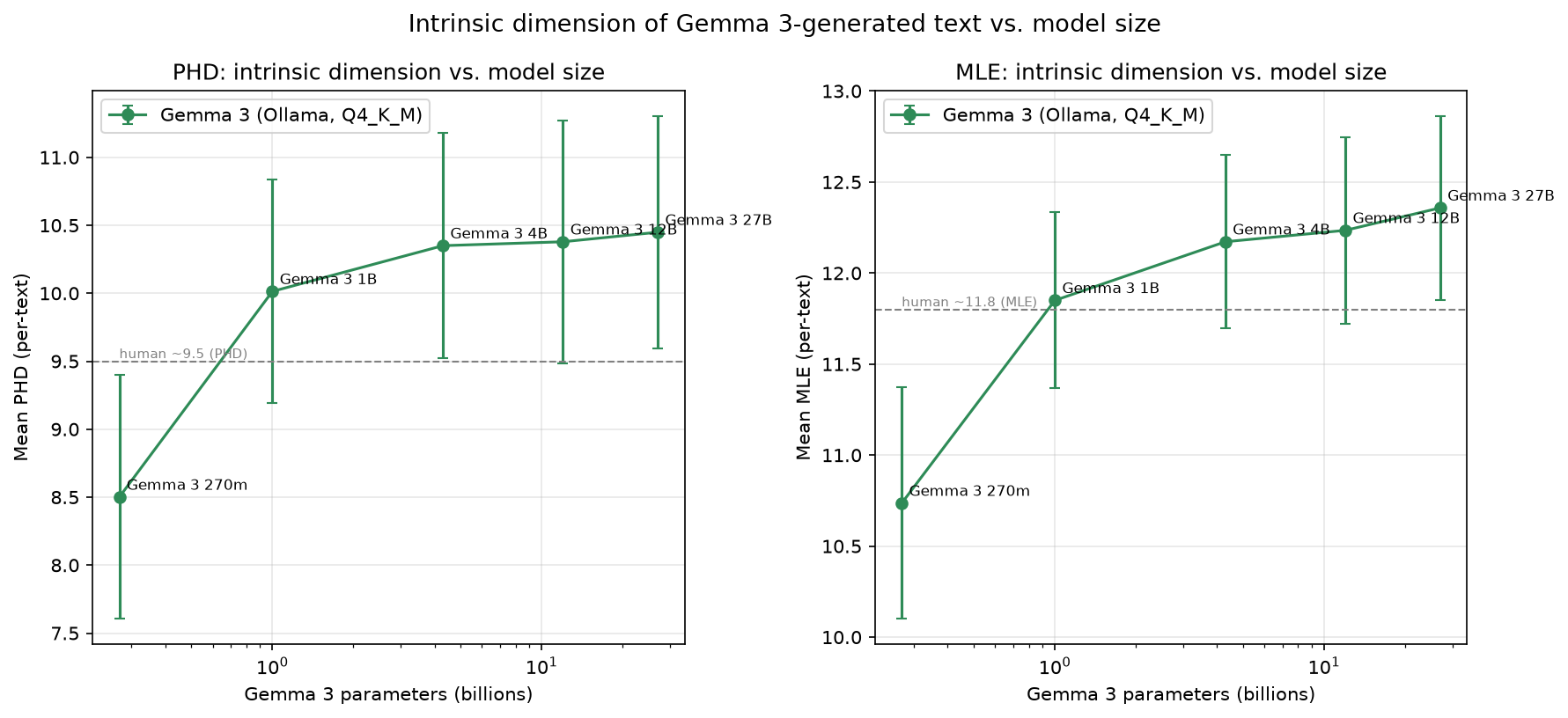}
	\caption{This experiment shows that ID evolution of generated text data increases through parameter count for a given class of open-source model Gemma 3.}
	\label{fig:ID_Evolution_parameters_gemma3}
\end{figure*}

Figure \ref{fig:ID_Evolution_parameters_gemma3} clearly shows that for the same class of models, with only the parameter count that varies, the ID increases substantially with the increasing parameter count, which shows that models with higher parameter count produce texts that are intrinsically richer and more creative \cite{vladislav25ID_texts}.

\subsection{Comparable performances give comparable IDs}
\label{Comparison ID}

Regarding the difference in capability with the different classes of models, one can see that most of the time, comparable capability regarding the current classic Benchmarks (MMLU \cite{mmlu}, GPQA Diamond \cite{gpqa}) give comparable PHD dimension between two models whose architectures are very different. We use reference values for SOTA benchmarks from Ollama to do the comparison. According to \cite{5team2025glm45agenticreasoningcoding} and to the benchmark available on Hugging-Face \footnote{https://huggingface.co/zai-org/GLM-4.7} or Ollama \footnote{https://ollama.com/library/glm-4.7-flash}, the GLM 4.7 Flash architecture performance is superior to the one of GPT-OSS 20b, with a Geometric Average of GLM-4.7 Flash of $53.6\%$ and the one of GPT-OSS 20B being of $41.1\%$. Table \ref{tab:Benchmark GLM-Qwen-GPT} shows that the Intrinsic dimension of generated texts is as well on par with these values, with $ID_{GLM-4.7-Flash}>ID_{GPT-OSS-20B}$. We can see through this example that different models with very different architectures (GLM-4.7 flash is a MoE architecture \cite{zhang2025mixtureexpertslargelanguage} and GPT-OSS is a dense model) can achieve comparable produced text ID when having comparable capability according to classic benchmarks, one still having greater capability than the other. Similar results are achieved by Qwen3-30B-A3B-Thinking, where it can be clearly seen on table \ref{tab:Benchmark GLM-Qwen-GPT} that the ID of generated text is inferior to the one of GLM-4.7-Flash, while at the same time being inferior to it on the classical benchmarks. We have the chain $ID_{Qwen3-30B-A3B} <ID_{GLM-4.7}$ while at the same time having similar order relation between the different classical SOTA benchmarks, especially regarding the Geometric Averages (GA) with $GA_{Qwen3-30B-A3B} < GA_{GLM-4.7}$. This means that the ID of generated text (either PHD or MLE) can be considered as a criterion for model comparison.

We compute the Arithmetic average and Geometric Average(GA) of the different SOTA accuracies: 

\begin{equation}
\label{GA}
    GA(x) = (\prod_i x_i)^{1/n}
\end{equation}

We propose to use the geometric average of the different accuracies of the classical benchmarks so that we just have one real value to compare between the models, that is the Geometric Average (GA) value as defined in equation \eqref{GA}.

Other benchmarks and families of models see the same process happening. For example, considering the benchmarks of Gemma 4, one can see that the order relations between the classical benchmarks of different models and the order relation between the ID of the embeddings of generated texts stay the same. Table \ref{tab:Benchmark_Gemma3_4} shows the fact that for most of the classical criteria that we note $crit$, we have $crit_{Gemma3:27b}<crit_{Gemma4:e2b}<crit_{Gemma4:e4b}<crit_{Gemma4:26B}<crit_{Gemma4:31B}$ and especially $GA_{Gemma3:27b}<GA_{Gemma4:e2b}<GA_{Gemma4:e4b}<GA_{Gemma4:26B}<GA_{Gemma4:31B}$. On table \ref{tab:Benchmark_Gemma3_4} we have exactly the same order relation with what concerns the ID of embeddings of generated texts: $ID_{Gemma3:27b}<ID_{Gemma4:e2b}<ID_{Gemma4:e4b}<ID_{Gemma4:26B}<ID_{Gemma4:31B}$, for most of the encoders. The SOTA benchmark for Gemma 4 is available in \cite{gemmateam2026gemma4technicalreport}.

\begin{table*}[h!]
    \caption{Benchmarks of different criteria for GLM 4.7-flash, Qwen 3-30B-A3B and GPT-OSS-20B.}
    \label{tab:Benchmark GLM-Qwen-GPT}
    \centering
    \makebox[\textwidth][c]{
    \begin{tabular}{c|c|c|c}
    \hline
     $Benchmark$ & $GLM-4.7-Flash$ & $Qwen3-30b-A3B$ & $GPT-OSS-20B$ \\ \hline

     AIME 25 & $91.6$ & $85.0$ & $91.7$ \\ \hline 
     GPQA & $\textbf{75.2}$ & $73.4$ & $71.5$ \\ \hline 
     LCB v6 & $64.0$ & $\textbf{66.0}$ & $61.0$ \\ \hline 
     HLE & $\textbf{14.4}$ & $9.8$ & $10.9$ \\ \hline 
     SWE-Bench Verified & $\textbf{59.2}$ & $22.0$ & $34.0$ \\ \hline
     $\tau^2-Bench$ & $\textbf{79.5}$ & $49.0$ & $47.7$ \\ \hline
     BrowseComp & $\textbf{42.8}$ & $2.29$ & $28.3$ \\ \hline
     Arithmetic Average* & $\textbf{61.0}$ & $43.92$ & $49.3$ \\ \hline
     Geometric Average* & $\textbf{53.6}$ & $26.8$ & $41.1$ \\ \hline
     PHD (RoBERTa) & $\mathbf{11.09\pm0.92}$ & $\mathit{10.78\pm0.90}$ & $10.49\pm0.87$ \\ \hline
     MLE (RoBERTa) & $\mathit{12.57\pm0.52}$ & $12.54\pm0.55$ & $\mathbf{12.58\pm0.54}$ \\\hline
     PHD (DeBERTaV3-Large) & $\mathbf{13.84\pm1.28}$ & $\mathit{13.21\pm1.31}$ & $12.44\pm1.25$ \\ \hline
     MLE (DeBERTaV3-Large) & $\mathbf{15.86\pm0.70}$ & $\mathit{15.78\pm0.79}$ & $15.40\pm0.85$ \\ \hline
     PHD (ModernBERT) & $\mathbf{9.83\pm0.93}$ & $\mathit{9.76\pm0.98}$ & $9.48\pm0.86$ \\ \hline
     MLE (ModernBERT) & $\mathit{15.12\pm1.00}$ & $\mathbf{15.15\pm1.04}$ & $14.77\pm0.97$
     
     \end{tabular}
     }
     
\end{table*}

One can see on Table \ref{tab:Benchmark GLM-Qwen-GPT} that the ID orderings between GLM-4.7 Flash, Qwen3-30b-13B and GPT-OSS-20B follow in general the same order: first, GLM-4.7-Flash has the highest ID value for PHD for RoBERTa-Base, DeBERTaV3-Large and ModernBERT embeddings and the second highest value for MLE for RoBERTa, on par with GPT-OSS-20B, and the ModernBERT encoder. We can see on this benchmark that the ID ordering in the different encoders mostly follows the ordering induced by the Geometric Average of the different SOTA benchmarks, with the model having the highest PHD and MLE being the highest one in terms of SOTA benchmarks.

What can be seen is that the $Geometric\_Average_{Model}$ follows approximately the same order relation as the $PHD_{Model}$: the highest GA accuracy is GLM-4.7-Flash with $53.6\%$ and the highest PHD is the one of GLM-4.7-Flash with $11.09$ on average. Then the last model is Qwen3-30B-A3B with $26.8\%$ GA accuracy and lower PHD of $10.78$. The order relation between the best and worse model stays the same whether we take into account the arithmetic average or the geometric average of the different classical benchmarks. The best model in terms of GA has the highest PHD overall for the three encoders, RoBERTa, DeBERTaV3-Large and ModernBERT.

We apply the same benchmarking process to another series of models where we can benchmark the output using different classical criteria. In the following table \ref{tab:Benchmark Qwen-Muse} we compare different versions of the Qwen Model family with the Muse-Glimmer class from Meta, the reference benchmark being available on Hugging-Face\footnote{https://huggingface.co/Qwen/Qwen3.8-27B} or Ollama\footnote{https://ollama.com/library/qwen3.8}. We to take into account the benchmarks where the three numbers are available for all the models.

\begin{table*}[h!]
    \caption{Benchmarks of different criteria for Qwen 3.8-27B, Qwen 3.6 27B and Muse-Glimmer 30B with RoBERTa embeddings.}
    \label{tab:Benchmark Qwen-Muse}
    \centering
    \makebox[\textwidth][c]{
    \begin{tabular}{c|c|c|c}
    \hline
     $Benchmark$ & $Qwen 3.8 \ 27B$ & $Qwen 3.6 \ 27 B$ & $Muse-Glimmer \ 30B$ \\ \hline

     Terminal Bench 2.1 & $\textbf{73.0}$ & $\mathit{63.4}$ & $51.7$ \\ \hline 
     SWE-Bench Pro & $\textbf{61.7}$ & $\mathit{53.5}$ & $51.2$ \\ \hline 
     IF Bench & $\textbf{79.5}$ & $\mathit{69.1}$ & $77.0$ \\ \hline 
     GPQA Diamond & $\textbf{89.2}$ & $\mathit{87.8}$ & $83.5$ \\ \hline 
     HLE & $\textbf{30.8}$ & $\mathit{24.0}$ & $22.0$ \\ \hline
     OSWorld-Verified & $\textbf{84.3}$ & $63.9$ & $\mathit{65.9}$ \\ \hline
     Charxiv(RQ) & $\textbf{83.7}$ & $78.4$ & $\mathit{78.8}$ \\ \hline
     OmnidocBench 1.5 & $\textbf{91.1}$ & $\mathit{89.4}$ & $75.8$ \\ \hline
     Arithmetic Average* & $\textbf{74.2}$ & $\mathit{66.2}$ & $63.23$ \\ \hline
     Geometric Average* & $\textbf{70.8}$ & $\mathit{62.1}$ & $59.0$ \\ \hline
     PHD (RoBERTa) & $\mathit{11.15\pm0.85}$ & $\mathbf{11.35\pm0.83}$ & $10.83\pm0.96$ \\ \hline
     MLE (RoBERTa) & $\mathbf{12.94\pm0.62}$ & $\mathit{12.88\pm0.58}$ & $12.65\pm0.67$ \\\hline
     PHD (DeBERTaV3-Large) & $13.56\pm1.11$ & $13.71\pm1.08$ & $\mathbf{13.72\pm1.22}$ \\ \hline
     MLE (DeBERTaV3-Large) & $\mathit{16.00\pm0.71}$ & $\mathbf{16.08\pm0.68}$ & $15.90\pm0.85$ \\ \hline
     PHD (ModernBERT) & $\mathit{9.94\pm0.84}$ & $\mathbf{10.27\pm0.84}$ & $9.77\pm0.97$ \\ \hline
     MLE (ModernBERT) & $\mathit{15.42\pm1.00}$ & $\mathbf{15.80\pm0.93}$ & $15.07\pm1.04$ \\ \hline
     \end{tabular}
     }
     
\end{table*}

Table \ref{tab:Benchmark Qwen-Muse} shows that at least one topological criterion for text creativity comparison, in this case the MLE Intrinsic Dimension of text data, follows the trend that can be seen on the Geometric Average of the classical criteria, only for the RoBERTa-based embeddings. In this case the results indicate that the GA is such that $GA_{Muse}<GA_{Qwen3.6}<GA_{Qwen3.8}$ and, in the same order, $MLE_{Muse}<MLE_{Qwen3.6}<MLE_{Qwen3.8}$. For the case of the PHD dimension, we have $PHD_{Muse}<PHD_{Qwen3.8}<PHD_{Qwen3.6}$, and the PHD dimension partly recovers the order relation of the GA for the different models. Therefore, it can be seen that for the two cases on Tables \ref{tab:Benchmark GLM-Qwen-GPT} and \ref{tab:Benchmark Qwen-Muse}, at least one ID estimation method of text embeddings recovers the order relation of the GA for the different classical benchmarks. The order relation given by the Arithmetic Average(AA) is the same in these two cases than the order relation given by the GA, and therefore it can be counted as valid. On Table \ref{tab:Benchmark Qwen-Muse} can be seen the fact that, on three cases out for four, for the MLE of DeBERTaV3-Large and of ModernBERT, and the PHD of ModernBERT, the model with the highest GA is second on the ID ordering.  

Other benchmarks with other classes of models were done in our study. Table \ref{tab:Benchmark_Gemma3_4} presents the values of PHD and MLE for the different criteria for the Gemma 4 case \cite{gemmateam2026gemma4technicalreport}. The advantage our method brings is that the verification can be done rapidly since it relies only on objective mathematical calculations and does not rely on slow and subjective human evaluation. Table \ref{tab:Benchmark_Gemma3_4} shows that the model with the highest GA value, Gemma 4 31B, has also the highest value for the PHD and MLE in two encoders, namely RoBERTa-base and ModernBERT. For DeBERTaV3-Large it has the second highest PHD and MLE after Gemma 4 e4B.

\begin{table*}[h!]
    \caption{Benchmarks of different criteria for Gemma 4 31B, Gemma 4 26B, Gemma 4 e4B, Gemma 4 e2B, Gemma 3 27B.}
    \label{tab:Benchmark_Gemma3_4}
    \centering
    \makebox[\textwidth][c]{
    \begin{tabular}{c|c|c|c|c|c}
    \hline
     $Benchmark$ & $Gemma \ 4 \ 31B$ & $Gemma \ 4 \ 26B$ & $Gemma \ 4 \ e4B$  & $Gemma \ 4 \ e2B$ & $Gemma \ 3 \ 27B$\\ \hline

     MMLU Pro & $\mathbf{85.2}$ & $\mathit{82.6}$ & $69.4$ & $60.0$ & $67.6$ \\ \hline 
     AIME 2026 no tools & $\mathbf{89.2}$ & $\mathit{88.3}$ & $42.5$ & $37.5$ & $20.8$ \\ \hline 
     LiveCodeBench v6 & $\mathbf{80.0}$ & $\mathit{77.1}$ & $52.0$ & $44.0$ & $29.1$ \\ \hline 
     CodeForces ELO & $\mathbf{2150}$ & $\mathit{1718}$ & $940$ & $633$ & $110$ \\ \hline 
     GPQA Diamond & $\mathbf{84.3}$ & $\mathit{82.3}$ & $58.6$ & $43.4$ & $42.4$ \\ \hline
     Tau2 & $\mathbf{76.9}$ & $68.2$ & $42.2$ & $24.5$ & $16.2$ \\ \hline
     HLE no tools & $\mathbf{19.5}$ & $\mathit{8.7}$ & $-$ & $-$ & $-$ \\ \hline
     HLE with search & $\mathbf{26.5}$ & $\mathit{17.2}$ & $-$ & $-$ & $-$ \\ \hline
     Big Bench Extra hard & $\mathbf{74.4}$ & $\mathit{64.8}$ & $33.1$ & $21.9$ & $19.3$ \\ \hline
     MMMLU & $\mathbf{88.4}$ & $\mathit{86.3}$ & $76.6$ & $67.4$ & $70.7$ \\ \hline
     MRCR v2 8 needle 128k & $\mathbf{66.4}$ & $\mathit{44.1}$ & $25.4$ & $19.1$ & $13.5$\\ \hline
     MATH-Vision & $\mathbf{85.6}$ & $\mathit{82.4}$ & $59.5$ & $52.4$ & $46.0$ \\ \hline
     Arithmetic Average* & $\mathbf{73.03}$ & $\mathit{65.15}$ & $44.07$ & $35.46$ & $29.71$ \\ \hline
     Geometric Average* & $\mathbf{66.59}$ & $\mathit{55.0}$ & $38.15$ & $30.6$ & $22.65$ \\ \hline
     PHD (RoBERTa) & $\mathbf{11.05\pm0.97}$ & $\mathit{11.02\pm0.91}$ & $10.83\pm0.98$ & $10.51\pm0.95$ & $10.45\pm0.86$ \\ \hline
     MLE (RoBERTa) & $\mathbf{12.52\pm0.54}$ & $\mathit{12.51\pm0.49}$ & $12.49\pm0.50$ & $12.13\pm0.65$ & $12.35\pm0.51$ \\\hline
     PHD (DeBERTaV3-Large) & $\mathit{13.77\pm1.24}$ & $13.39\pm1.19$ & $\mathbf{13.82\pm1.47}$ & $13.34\pm1.34$ & $13.42\pm1.30$ \\ \hline
     MLE (DeBERTaV3-Large) & $\mathit{15.69\pm0.67}$ & $15.55\pm0.67$ & $\mathbf{15.73\pm0.94}$ & $15.29\pm0.74$ & $15.45\pm0.81$ \\\hline
     PHD (ModernBERT) & $\mathbf{10.00\pm0.96}$ & $\mathit{9.87\pm0.88}$ & $9.77\pm1.00$ & $9.46\pm0.97$ & $9.65\pm0.94$ \\ \hline
     MLE (ModernBERT) & $\mathbf{15.29\pm1.00}$ & $15.04\pm0.92$ & $15.11\pm1.02$ & $14.43\pm1.03$ & $\mathit{15.09\pm1.01}$ \\ \hline
     \end{tabular}
     }
     
\end{table*}

An important aspect of the use of PHD and MLE criteria are the fact that the quality of the output of open-source models can be directly compared to the quality of the output of closed-source models, and see to which class of closed-source model an open-source model is equivalent to relatively to its quality. Therefore the lag between the development of closed-source and open-source models can be quantified and users can have an idea of the level of the output of an LLM through one number that summarizes the model's creativity and information content present in the text.

\begin{figure*}[h!]
	\centering
	\includegraphics[width=1\linewidth]{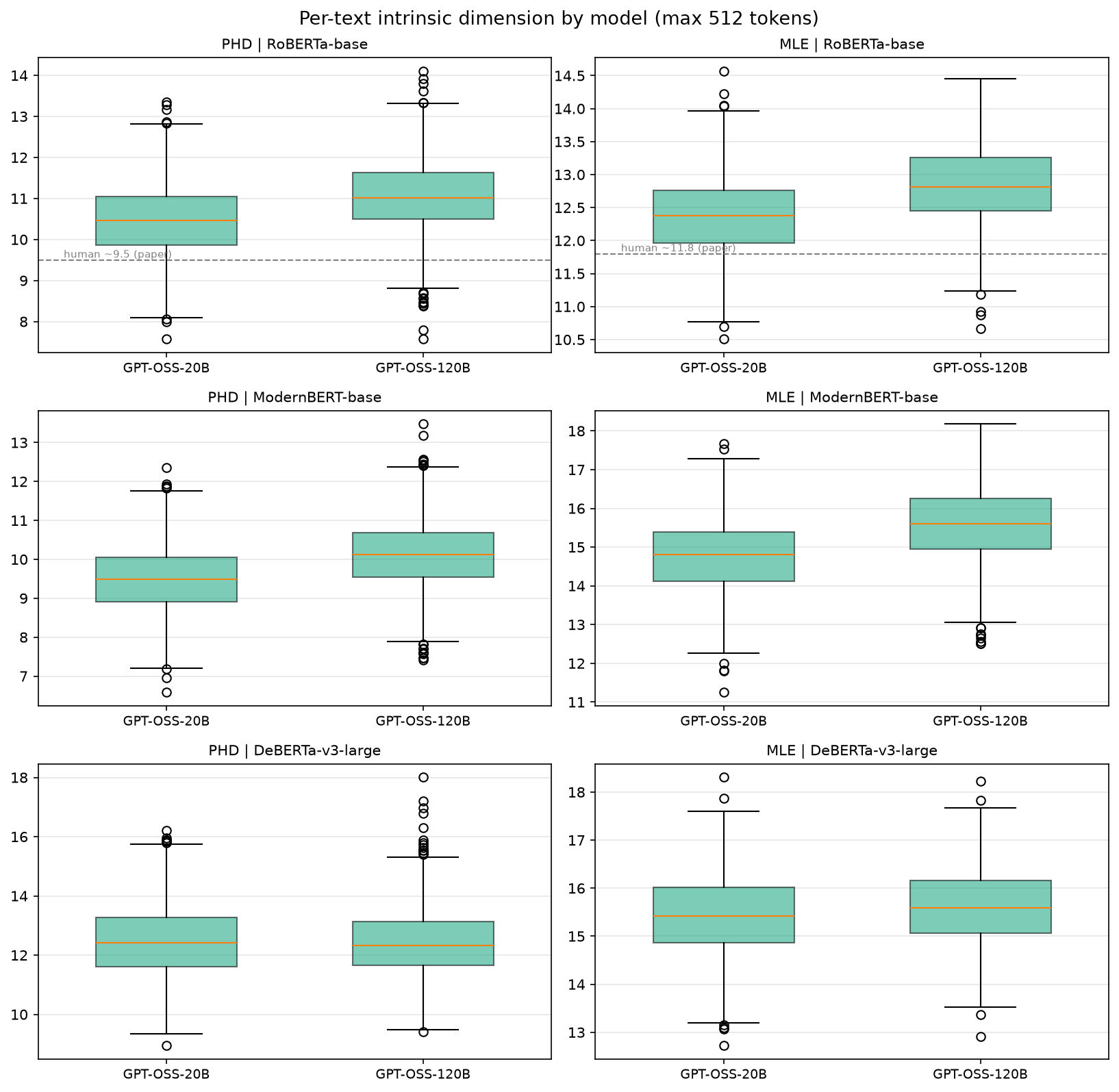}
	\caption{This experiment shows that ID of generated text data increases for the GPT-OSS class passing from 20B to 120B parameters for 3 different encoders: DeBERTaV3-Large, MdernBERT and ROoBERTa-base. It shows a clear increase of PHD and MLE for at least two of the encoders, ModernBERT and RoBERTa-base.}
	\label{fig:ID_Evolution_gpt_oss}
\end{figure*}

\section{Discussion}

We provide a new way of benchmarking models between each other, and as with every criterion, our new criterion brings only partial information about the capacity of the LLM. This is why we compared it with the Geometric and Arithmetic averages of the SOTA criteria, so that we can have a synthetic overview of the capabilities of the models regarding their capability in the classical SOTA benchmarks. Our new topological criterion only brings a new partial evaluation method and enables us to establish a partial order relation between the models, mainly judging the text model's information content, because sometimes models that have a higher geometric average for their SOTA criteria have a lower PHD or MLE ID or vice-versa. Therefore the new technique brings relevant topological information about the diversity of the generated texts and brings a new way to calculate and synthesize the information of the current SOTA. On the different tables \ref{tab:Benchmark GLM-Qwen-GPT}, \ref{tab:Benchmark Qwen-Muse} and \ref{tab:Benchmark_Gemma3_4} it can be seen that suboptimal models may sometimes achieve optimal values for certain SOTA criteria. Most of the time the PHD and MLE criteria agree on the order relation but are not always in the same direction. This discrepancy has to be noted, and it relates to the difficulty of the evaluation of the topological dimension using a finite passage, and the fact that the two methods do not use the same principle: the PHD method is a fractal dimension approximation method and does not rely on the manifold hypothesis while the second one, MLE, relies upon it. The new proposed criterion is not an exception to the empirical rule, showing that, like the other methods, it brings partial information that has to be completed by SOTA benchmarks, while at the same time being a novel criterion to establish text embeddings' topological complexity.

The reversal finding is an important one that will need to be investigated further in future work, where we will investigate if automated text detection can use the fact that AI-generated text has substantially higher ID than human text, for example. It implies that if this trend continues, this may pose challenges for model evaluation methods since future models might produce text that may be too difficult to decipher or whose complexity might be too high for normal human feedback.

The main limitations of our work are that only one language was used to benchmark models in the prompts, and it was the English language. Future work will address this by extending the study to different world languages such as Chinese or French and will have to do a multilingual study to determine if the observed trend is invariant to language. We also fixed the word length to 220 words and might investigate in the future what happens when answers of different sizes are generated. It is possible that recent models' capabilities are more constrained than earlier ones when using a fixed and relatively low amount of words as was done here, constraining the complete expression of their full potential. Another limitation is that the current method evaluates open-ended text diversity and complexity but does not evaluate factual accuracy, or instruction following.

\section{Conclusion}

This paper presents a new way to benchmark LLMs between each other that leverages the topological complexity of the text embeddings through the calculation of the embeddings' intrinsic dimension through two main ID estimation methods, PHD and MLE, and through three encoders, RoBERTa-base \cite{liu2019robertarobustlyoptimizedbert}, DeBERTaV3-Large \cite{he2023debertav3improvingdebertausing} and ModernBERT \cite{modernbert_warner-etal-2025-smarter}. Our results show that the order relation in the ID values between models is in general kept between the different considered encoders and ID estimation methods, i.e. a change in the encoder or ID estimation method will show most of the time the same order relation between models. We also show that ID increases through model publication time and through model parameters. It is shown that there is a linear relationship between the increase of PHD and the information content of the text, providing empirical support for the criterion as a proxy for model text complexity benchmarking. Publicly available benchmark scores are completed by our criterion and it shows a confirmation of the SOTA benchmarks by the comparison of the GAs of SOTA benchmarks and the ID of generated text embeddings. A reversal of the findings of \cite{tulchinskii2023id_robust} is observed, where the ID of recent LLM text embeddings is now higher than human text ID. We leave for future work the fact of showing that this might be a new way to detect artificially-generated texts, by evaluating text intrinsic dimension and showing that its ID is statistically significantly higher than a human-written text.

\bibliographystyle{plain}
\bibliography{references}

\end{document}